\documentclass[conference]{IEEEtran}
\usepackage{times}

\usepackage[numbers,sort&compress]{natbib}
\usepackage{multicol}
\usepackage[bookmarks=true]{hyperref}

\usepackage{amsmath,amssymb}
\usepackage{graphicx}
\usepackage{booktabs}
\usepackage{multirow}
\usepackage{xcolor}
\usepackage{tikz}
\usetikzlibrary{positioning,arrows.meta,fit,calc}
\usepackage[capitalise]{cleveref}

\definecolor{plum}{RGB}{142,69,133}

\newcommand{\sd}[2]{#1\,{\scriptsize$\pm$#2}}           
\newcommand{\best}[1]{\textbf{#1}}        
\newcommand{\second}[1]{\underline{#1}}   

\newcommand{\rev}{\normalcolor}
\makeatletter
\let\orig@makecaption\@makecaption
\newcommand{\captioncolor}{}

\long\def\@makecaption#1#2{{\captioncolor\orig@makecaption{#1}{#2}}}
\makeatother

\makeatletter\newcommand{\doi}[1]{\@gobble}\makeatother

\begin{document}

\title{Learning Lagrangians as Transferable Material Primitives for Manipulating Flexible Objects\vspace*{-0.5em}}

\author{\authorblockN{Lyra Zhornyak and M. Ani Hsieh}
\authorblockA{University of Pennsylvania, Philadelphia, PA, USA\\
\{zhornyak, mya\}@engineering.upenn.edu}\vspace*{-2em}}

\maketitle

\begin{abstract}
Manipulating a flexible object requires accurate models of its dynamics, especially for quick motion.
Typical maneuvers of the object, such as moving a payload or making contact with the environment, result in these dynamics being qualitatively different from movement in open space, yet learned models usually treat the object and its configuration as a single system to be learned, hampering generalization.
Instead of confounding the physics in this way, we propose learning a \emph{material primitive}: a pointwise, continuous learned model of the flexible material inside a Lagrangian formulation.
This primitive is independent of the evaluated domain, reducing changes in the configuration to constraints on the degrees of freedom without requiring retraining.
We demonstrate this behavior in simulation on a steel strip held by a robotic arm, trained on only a single 15\,s video, and evaluate predictions and plans of the strip's motion without feedback.
Compared with existing residual-correction methods on rod models, we achieve half the error on motions and boundary conditions beyond the training data, at similar time cost.
Preliminary experiments on real video of a vibrating ruler suggest the improvement in transfer extends beyond simulation.

\end{abstract}

\IEEEpeerreviewmaketitle

\section{Introduction}\label{sec:intro}

Flexible materials present an opportunity for robotics because they can make robots lighter~\citep{deluca2016flexible}, more energy efficient~\citep{subedi2020review}, and compliant to their environment~\citep{rus2015design}.
However, the same materials inherently result in underactuated systems~\citep{deluca2016flexible}, requiring either large safety margins or high-fidelity models of the dynamics.
Broadly speaking, such models have taken one of two approaches: either treat the entire system as an unknown~\citep{yan2020self,sanchez2020learning}, requiring a large amount of training data, or use a simplified model of the dynamics and learn a residual against it~\citep{chen2024deform,mamedov2025learning}.
In both cases, typical methods have framed the task as learning the dynamics of \emph{this} object in \emph{this} environment manipulated in \emph{this} way.
Change the configuration with a payload or obstacle not seen in training, and the same models degrade significantly or fail completely.

\begin{figure}[t]
\centering
\includegraphics[width=\columnwidth]{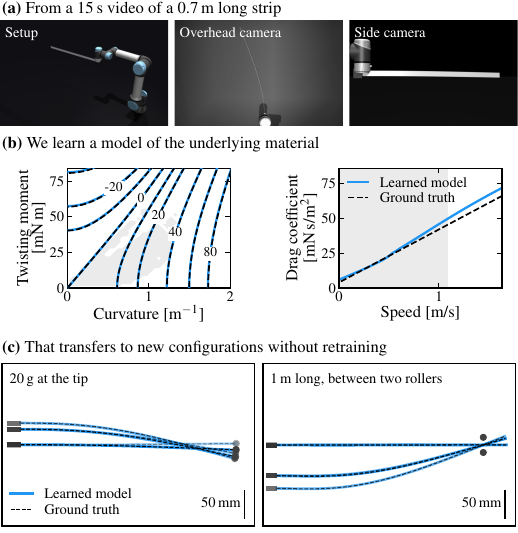}
\caption{A Lagrangian model is trained on a single 15\,s video of a thin steel strip and reused in new configurations without retraining, in simulation. (a) A six-axis arm holds a 0.7\,m strip with its width vertical, observed by an overhead and a side camera. (b) The learned laws (blue, mean of five trainings) against the simulation's own (dashed): left, contours of the elastic energy [mJ/m] over curvature and twisting moment; right, the drag coefficient. Shaded regions indicate the range covered by the training video. (c) Not retrained, the model predicts the strip with a 20\,g payload and extended to 1\,m with its end sliding between two rollers (overhead view).}
\label{fig:teaser}
\end{figure}

One can obtain generalization by using a known physical model and identifying its parameters~\citep{atkeson1986estimation}, but this is only as accurate as the physics it assumes.
Yet the material is the same in every configuration.
More recent approaches instead learn constitutive laws inside physical models~\citep{ma2023nclaw}, separating the learned physics from the configuration.
A Lagrangian approach is of particular interest for elastic materials, whose dynamics is a continual exchange between kinetic and potential energies along an energy manifold whose shape is learned.
Loads and obstacles then enter as constraints on the degrees of freedom.
We extend recent work on learning continuous Lagrangian densities~\citep{zhornyak2026elm} to a thin steel strip manipulated by a robot arm, and test how the Lagrangian acts as a transferable material primitive across configurations (\cref{fig:teaser}).

\section{Related Work}\label{sec:related}

\subsection{Learned dynamics of deformable linear objects}\label{sec:learned_dlo}
Existing learning approaches mostly differ in what they assume about the underlying physics.
Black-box models such as bidirectional LSTMs~\citep{yan2020self} and graph network simulators (GNS)~\citep{sanchez2020learning} do not assume an underlying physical model and thus the object's dynamics are learned entirely from data.
A pseudo-rigid-body (PRB) chain with learned joint torques~\citep{mamedov2025learning} can learn models from a single trajectory, but it assumes a chain of rigid links that bends only at its joints, not a continuously flexible material.
DEFORM~\citep{chen2024deform} identifies the stiffness of a discrete elastic rod (DER)~\citep{bergou2008discrete} and adds a learned residual over the entire state of the system, but is tied to its discretization.
Residuals can also be learned locally, to predict a corrective acceleration field on a variety of configurations~\citep{cho2026rafl}, though what is learned is still an unstructured correction to a model.
A fully physical model can be achieved by identifying constant coefficients~\citep{javdani2011modeling,chen2025accurate}, but stiffness or damping that varies with the motion becomes difficult to model.

\subsection{Structure-preserving learning}
Structure-preserving models learn dynamics such that the underlying symmetries and conserved quantities (the structure) are preserved by construction.
Lagrangian and Hamiltonian networks~\citep{lutter2019deep,greydanus2019hamiltonian} learn the energy terms of a system, from which the equations of motion follow, while variational integrator networks~\citep{saemundsson2020variational} build the same structure directly into the time step of the network.
Neither contains spatial derivatives, so a continuous object must first be discretized.
\citet{offen2024learning} present one such method, learning a discrete Lagrangian density with spatial differences on a prescribed lattice.
Euler--Lagrange Minimization (ELM)~\citep{zhornyak2026elm} instead integrates a learned continuous density of a field and its spatial derivatives, independent of any discretization.
The main contribution of this work builds upon ELM, adding dissipation and constraints, to develop models of flexible objects that are learned from a single video and transfer to new configurations without retraining, enabling a robot's motions to be planned through them.
\rev
\section{Problem Formulation}\label{sec:problem}

\subsection{Lagrangian formulation of a flexible object}\label{sec:rod}
Let \(\mathbf{r}(s,t)\) be the displacement field of a flexible object over time \(t\) and a material coordinate \(s\).
Assuming a one-dimensional object, \(s\in[0,\ell]\) indicates the position along its length.
The dynamics of this system can be described by the composition of a purely conservative Lagrangian density \(\mathcal{L}(\mathbf{r}, \mathbf{r}_t, \mathbf{r}_s, \mathbf{r}_{ss})\) and the dissipative force \(\mathbf{f}\).
By d'Alembert's principle, the motion of the object is a stationary point of the action \(S=\iint\mathcal{L}\,\mathrm{d}s\,\mathrm{d}t\), up to the work done by \(\mathbf{f}\).
It therefore satisfies the Euler--Lagrange equation at every point:
\begin{equation}
\frac{\mathrm{d}}{\mathrm{d}t}\frac{\partial\mathcal{L}}{\partial \mathbf{r}_t}
+\frac{\mathrm{d}}{\mathrm{d}s}\frac{\partial\mathcal{L}}{\partial \mathbf{r}_s}
-\frac{\mathrm{d}^2}{\mathrm{d}s^2}\frac{\partial\mathcal{L}}{\partial \mathbf{r}_{ss}}
-\frac{\partial\mathcal{L}}{\partial \mathbf{r}} = \mathbf{f}.
\label{eq:el}
\end{equation}
The densities \(\mathcal{L}\) and \(\mathbf{f}\) describe only the material, not its boundaries, leading us to the following hypothesis:

\begin{center}
\fbox{\begin{minipage}{0.96\columnwidth}
\textbf{Hypothesis.} 
By learning the Lagrangian and dissipation densities of a flexible object, one obtains a \emph{material primitive}: a model that represents the physics of the material, disentangled from the configuration of the system.
Such a primitive is i) learnable: identifiable from a single video; ii) transferable: retains fidelity under boundary conditions and configurations categorically different from the training data; and iii) usable: accurate and fast enough to plan a robot's motions through.
\end{minipage}}
\end{center}

\subsection{Euler--Lagrange Minimization}\label{sec:background}

This work builds on ELM~\citep{zhornyak2026elm} to simulate a system from a learned Lagrangian density; we summarize it briefly.
Unlike variational integrators, which discretize the action~\citep{marsden2001discrete}, ELM enforces the Euler--Lagrange equation~\eqref{eq:el} itself.
The degrees of freedom (DOFs) of each point along the object are its position and its derivatives in space and time, from which a smooth local field \(\hat{\mathbf{r}}\) is interpolated.
At each time step, we solve for the DOFs at the next step such that \cref{eq:el} holds for \(\hat{\mathbf{r}}\) at a set of sample points, with the derivatives of \(\mathcal{L}\) obtained by automatic differentiation.

ELM has three properties that make it suited for learned Lagrangians that act as transferable material primitives: it is differentiable, allowing a model to be trained directly from observations of positions; it evaluates the learned quantities pointwise, making the model independent of resolution or evaluated shape; and boundaries and interactions can be directly represented as constraints on the DOFs, requiring no special coupling.
\rev{}

\subsection{Example: Lagrangian formulation of a thin strip}\label{sec:strip}
\begin{figure}[t]
\centering
\includegraphics[width=\columnwidth]{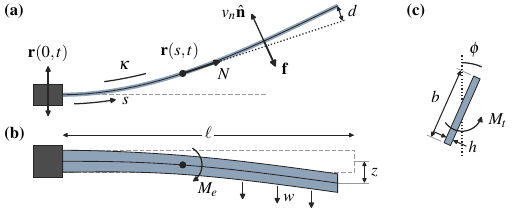}
\caption{The strip, held with its width vertical: (a) overhead view, (b) side view, and (c) section at \(s\). Roll and sag exaggerated for illustrative purposes. The weight beyond \(s\), up to \(d\) off the tangent at \(s\), applies the torque \(M_t\), rolls the section and lets the strip sag.}
\label{fig:model}
\end{figure}

To test the hypothesis, we focus on an experimental setup that exhibits geometric rather than material nonlinearities: a thin strip (thickness \(h\), width \(b\gg h\)) is held such that its width is vertical.
In this way, the learned laws on a real strip can be evaluated against the expected geometric relationship~\citep{audoly2021ribbons}.
We describe the strip (\cref{fig:model}) by its centerline \({\mathbf{r}(s,t)\in\mathbb{R}^2}\), \({s\in[0,\ell]}\), visible to the overhead camera.
Two additional quantities are derived from \(\mathbf{r}\) by a first-order approximation: the roll \(\phi\) of the section and the height \(z\), the latter visible to the side camera.
When the strip is bent, the weight beyond \(s\) applies a torque about the tangent at \(s\), rolling that section and causing the strip to sag.
This lateral--torsional coupling lowers the first frequency of the 0.7\,m strip by 7\,\% and would buckle a 1\,m strip held in the same way under its own weight.

The Lagrangian density of this strip is the kinetic minus the elastic and the gravitational energy,
\begin{equation}
\mathcal{L} = \tfrac12\,\mu\,|\mathbf{r}_t|^2 - \Psi(\kappa, M_t) - w\,z,\qquad |\mathbf r_s|=1,
\label{eq:lagrangian}
\end{equation}
with \(\kappa=\mathbf{r}_s\times\mathbf{r}_{ss}\) the curvature in the overhead view, \(\mu\) the inertial mass per length (with the added mass of air~\citep{sader1998frequency}), \(w\) the weight per length, and inextensibility enforced by a tension \(N\) acting as a Lagrange multiplier.
The elastic energy \(\Psi\) is a function of \(\kappa\) and the twisting moment \(M_t\), the Legendre conjugate of the twist rate \(\phi_s\) such that \(\phi_s=-\partial\Psi/\partial M_t\).
A rolled strip twists and sags when allowed to bend under gravity, \(z_{ss}=-\kappa\phi-M_e/EI_e\).
The roll sends the curvature downward, and the weight beyond \(s\), with moment \(M_e=w(\ell-s)^2/2\), slightly bends the strip against its width with stiffness \(EI_e\).
Neglecting the rotational and the vertical inertia and integrating by parts, we find the gravitational energy and the twisting moment and eliminate the roll:
\begin{equation}
\int\! w z\,\mathrm{d}s=-\!\int\! M_e\kappa\phi\,\mathrm{d}s+\mathrm{const},\quad
M_t = \int_s^\ell\! M_e\,\kappa\,\mathrm{d}s'.
\label{eq:roll}
\end{equation}
With \(\phi_s\) given by \(\Psi\), the roll adds no unknowns.
This reduction is first order in the roll.

Dissipation enters as the force \(\mathbf f\) in \cref{eq:el}, the drag of air on the face of the strip.
With \(\hat{\mathbf n}\) the face normal and \(v_n=\mathbf{r}_t\cdot\hat{\mathbf n}\),
\begin{equation}
\mathbf f = -\,c(|v_n|)\,v_n\,\hat{\mathbf n},
\label{eq:drag}
\end{equation}
which derives from a non-negative Rayleigh function.

\rev
\section{Method}\label{sec:method}

\subsection{The material primitive}\label{sec:primitive}
To better condition learning, we separate \(\Psi\) into bending and torsional components: 
\begin{equation}
\Psi(\kappa,M_t) = \tfrac12\,k_b(\kappa^2)\,\kappa^2 - \frac{1}{2}k_t^{-1}(\kappa^2)M_t^2.
\label{eq:law}
\end{equation}
Together with \cref{eq:drag}, the learned components are the bending stiffness \(k_b\), the torsional stiffness \(k_t\), and the drag \(c\).
In a real strip neither is constant~\citep{audoly2021ribbons}.
The two stiffnesses are implemented as one feed-forward network of \(\kappa^2\) while the drag is a second network of \(|v_n|\), each with two hidden layers of 16 tanh units (659 weights in total) and a final activation \(\mathrm{softplus}(\cdot)^2\) such that both stiffnesses are positive and the drag only removes energy.
This formulation makes three assumptions: the material is uniform along the strip, it does not exhibit bend--twist coupling and is even in \(\kappa\), and drag acts on the face only.

\subsection{Simulation and training details}\label{sec:setup}
The setup, shown in \cref{fig:teaser}a, uses a generic six-axis arm~\citep{menagerie2022github} and is simulated in MuJoCo~\citep{todorov2012mujoco}.
The end effector of the arm holds an AISI 301 stainless steel strip (\(0.508\times25.4\)\,mm, 0.7\,m free) with its width vertical: a 40-element elastic rod that bends about both axes and twists, with face-normal drag \(c_1+c_2|v_n|\) and the added mass of air.
We call the end held by the arm the clamp (\(s=0\)) and the opposite end the tip (\(s=\ell\)).
Two cameras render \(1280\times720\) frames at 150 frames per second, one overhead and one at the side, and every model is trained directly from the profiles extracted from the camera frames.
All models are implemented in JAX~\citep{jax2018github}.

\begin{figure}[t]
\centering
\includegraphics[width=\columnwidth]{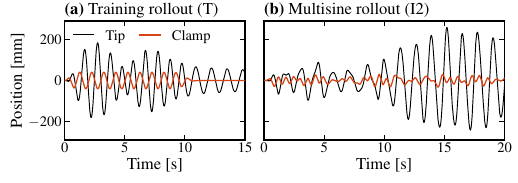}
\caption{The clamp's (\(s=0\)) and the tip's (\(s=\ell\)) sideways motion in two experiments: (a) the training trajectory T and (b) the multisine I2.}
\label{fig:records}
\end{figure}

The training trajectory (T in \cref{tab:exp}, \cref{fig:records}a) is a 15\,s simulation: the clamp follows a 1\,Hz sinusoid for 10\,s, then is held steady for 5\,s as the strip's oscillation decays.
The model is trained on the whole rollout through the integrator, with derivatives calculated via the implicit function theorem.
The least-squares error of the centerline and height against the camera frames is treated as the objective function.
The mean squares of \((\log\partial^2\Psi/\partial\kappa^2)''\), \((\log k_t)''\) and \(c''/c\) are used as shape priors to regularize the fit on the edges of the training domain, representing 3\,\% of the final objective value.
Levenberg--Marquardt optimization first fits constants in place of the networks, used to initialize the weights of the networks before they are likewise fit.

\subsection{Experiment setups}
Every model is trained once, on one experiment (T), and tested on nine others (\cref{tab:exp}).
In all ten, the DOFs at the clamp are prescribed from the clamp's position and direction from the overhead camera; natural conditions for a free end (zero moment, shear, tension) close the system.
The input experiments (I) test how the model responds to a change in the driving frequency, with I2 a sum of six sinusoids of random frequency (0.3\,Hz to 2\,Hz), phase and amplitude (\cref{fig:records}b).
The extrapolation experiments (X) test a broader range of driven behavior: larger amplitudes (X1), damping behavior (X2), and high-frequency inputs (X3).
The load experiments (L) test how the model behaves when the strip carries a load; in the model it is a point mass at the tip, and its weight adds to \(M_e\).
Finally, the roller experiments (R) test the material model itself in conditions categorically different from the training data: a longer strip (1\,m) with a new boundary condition, rollers 0.9\,m from the clamp.
The rollers are one constraint at the moving crossing point \(s_g(t)\), \(y(s_g(t),t)=0\), whose multiplier force is spread over a narrow bell around \(s_g\).
Every model is rolled out open loop from rest and driven only by the clamp, then scored by the RMS overhead-view distance to the ground truth over 41 nodes and all frames.
The ten experiments are then repeated on an imperfect setup: the strip sits 0.5\(^\circ\) off about each axis in the clamp with a rest twist of 1\(^\circ\)/m, the clamp turns 0.1\(^\circ\) per m/s\(^2\) of acceleration, and the camera measures the clamp track to \(\pm0.1\)\,mm.

\begin{table}[t]
\centering
\caption{Experiment details on the simulated strip. T is the training trajectory; the strip is 0.7\,m long unless noted.}
\label{tab:exp}
\setlength{\tabcolsep}{3pt}
\small
\begin{tabular}{@{}lllll@{}}
\toprule
& Clamp range & Frequency & End condition & Additional \\
\midrule
T & \(\pm40\)\,mm & 1\,Hz & free & 5\,s final hold \\
I1 & \(\pm40\)\,mm & 1.3\,Hz & free & \\
I2 & \(\pm40\)\,mm & multisine & free & 0.46--1.68\,Hz \\
X1 & \(\pm60\)\,mm & 1\,Hz & free & \\
X2 & \(\pm30\)\,mm & 1.25\,Hz & free & 30\,s final hold \\
X3 & \(\pm10\)\,mm & 3\,Hz & free & \\
L10 & \(\pm40\)\,mm & 1\,Hz & 10\,g payload & \\
L20 & \(\pm40\)\,mm & 1\,Hz & 20\,g payload & \\
R1 & \(\pm80\)\,mm & 0.75\,Hz & rollers & 1\,m strip \\
R2 & \(\pm60\)\,mm & 1.25\,Hz & rollers & 1\,m strip \\
\bottomrule
\end{tabular}
\end{table}

\begin{table*}[t]
\centering
\caption{Overhead-view deviation from the ground truth [mm RMS], mean and one standard deviation over five trainings on T alone. Bold and underlined numbers indicate the lowest and second-lowest errors in each column. A ``/'' marks a configuration the model cannot run. Run time is measured per camera frame on one CPU core, float32, on the 0.7\,m strip (real time 6.7\,ms).}
\label{tab:main}
\setlength{\tabcolsep}{3.0pt}
\small
\begin{tabular}{l c cc ccc cc cc c}
\toprule
& Train & \multicolumn{2}{c}{New input} & \multicolumn{3}{c}{Extrapolation} & \multicolumn{2}{c}{Payload} & \multicolumn{2}{c}{1\,m, roller guide} & Time \\
\cmidrule(lr){3-4}\cmidrule(lr){5-7}\cmidrule(lr){8-9}\cmidrule(lr){10-11}
Model & T & I1 & I2 & X1 & X2 & X3 & L10 & L20 & R1 & R2 & [ms] \\
\midrule
GNS~\citep{sanchez2020learning} & \sd{32.8}{11.4} & \sd{45.0}{11.6} & \sd{69.4}{35.8} & \sd{72.3}{24.4} & \sd{98.7}{117} & \sd{73.8}{49.1} & / & / & / & / & 0.15 \\
Bi-LSTM~\citep{yan2020self} & \sd{6.30}{3.79} & \sd{18.3}{2.95} & \sd{45.3}{2.85} & \sd{35.4}{1.31} & \sd{15.1}{0.92} & \sd{10.5}{2.68} & / & / & / & / & 0.28 \\
PRB~\citep{mamedov2025learning} & 7.11 & 4.79 & 12.4 & 13.5 & 5.06 & 3.61 & 9.30 & 7.02 & / & / & 0.015 \\
\quad + NN~\citep{mamedov2025learning} & \sd{1.85}{0.61} & \sd{1.00}{0.14} & \sd{9.48}{1.04} & \sd{6.41}{1.40} & \sd{1.25}{0.22} & \sd{1.07}{0.52} & \sd{12.8}{0.15} & \sd{8.63}{0.14} & / & / & 0.028 \\
DER~\citep{bergou2008discrete}, fitted & 3.07 & 1.65 & 5.39 & 8.03 & 5.52 & \second{0.07} & 2.24 & 1.87 & \second{0.30} & \second{0.82} & 1.61 \\
\quad + local NN & \second{\sd{0.15}{0.01}} & \sd{0.45}{0.02} & \best{\sd{0.37}{0.04}} & \sd{2.13}{0.23} & \second{\sd{0.54}{0.20}} & \sd{0.10}{0.00} & \sd{0.96}{0.24} & \sd{1.47}{0.19} & \sd{0.44}{0.03} & \sd{1.10}{0.06} & 1.62 \\
DEFORM~\citep{chen2024deform} & \sd{0.16}{0.01} & \second{\sd{0.33}{0.05}} & \sd{0.43}{0.06} & \second{\sd{1.79}{0.27}} & \second{\sd{0.54}{0.32}} & \second{\sd{0.07}{0.01}} & \second{\sd{0.62}{0.10}} & \second{\sd{0.70}{0.06}} & / & / & 0.74 \\
\midrule
\textbf{Ours} & \best{\sd{0.08}{0.00}} & \best{\sd{0.29}{0.02}} & \second{\sd{0.42}{0.03}} & \best{\sd{0.56}{0.06}} & \best{\sd{0.29}{0.15}} & \best{\sd{0.04}{0.00}} & \best{\sd{0.29}{0.02}} & \best{\sd{0.39}{0.04}} & \best{\sd{0.18}{0.00}} & \best{\sd{0.65}{0.00}} & 0.98 \\
\bottomrule
\end{tabular}
\end{table*}

\section{Experiments}\label{sec:results}

The three claims of the hypothesis are evaluated on a progressive set of experiments: \cref{sec:motions} validates that the primitive can be learned from a single video, \cref{sec:transfer} tests its performance in new configurations, and \cref{sec:plan} demonstrates its utility in planning.
\Cref{sec:real} then concludes with a preliminary examination of how real conditions affect the model.
Unless noted, performance is the root-mean-square (RMS) distance in mm from the ground truth, and is compared against the models of \cref{sec:learned_dlo} trained on the same trajectory T.
These comparisons include GNS and Bi-LSTM, a PRB chain without and with learned joint torques, a DER adapted to this strip with fitted constants, this DER with a local residual, and DEFORM built on this DER.

\subsection{Learning from a single video}\label{sec:motions}
The most apparent conclusion from \cref{tab:main} is the effectiveness of an underlying model in producing accurate predictions from a single video.
GNS and Bi-LSTM are not provided with sufficient training data to learn the dynamics, and are beaten by the simple learned torques on the PRB model;
to produce sub-millimeter predictions appears to require a model that is built on the physics of the system.
As shown in \cref{fig:teaser}b, our method is able to produce reasonable extrapolations of the learned laws beyond the range of the training data, and is the most accurate model in every experiment except I2.

The simulation in MuJoCo is itself a discretized rod, differing from DER only in some additional nonlinearities.
Experiment I2 provides some clue as to why DEFORM is not able to generalize to new experiments as accurately as our method: the multisine input of this experiment straddles the resonance frequency of the strip, resulting in a trajectory dominated by the first mode of vibration.
This suggests that while the fundamental frequency is equally identifiable by both methods, the Lagrangian approach of our method is better able to follow how that frequency shifts with amplitude (X1).

\subsection{Transfer to new configurations}\label{sec:transfer}
By updating the underlying physics model with the new configuration, models built on the physics of the system also enable transfer without retraining.
For example, a payload and a roller guide both change the shapes and frequencies of the strip, but not its material.
A residual on a simplified model of the dynamics, as in DEFORM, is tuned to the training data and can lose some of this benefit or cannot be applied at all on the longer strip.
By contrast, our model learns the material's Lagrangian and dissipation densities, which are independent of the configuration.
This results in our model having about half the error of the next best learned approach on the payload and roller experiments.

\subsection{Planning through the model}\label{sec:plan}
For robotic planning applications, a model must be fast as well as accurate.
As each learned component in our method is a scalar function, we can compile the models into spline tables.
These compiled models run about seven times faster than real time on one CPU core (\cref{tab:main}), comparable to DEFORM.

\begin{figure}[t]
\centering
\includegraphics[width=\columnwidth]{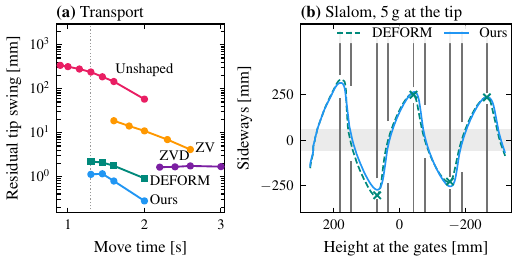}
\caption{Comparisons of motions planned through different methods, executed open loop in the simulated setup. (a) Transport: The peak tip swing after a planned 0.4\,m rest-to-rest move against the move time (mean over five trainings). The dotted vertical line indicates the strip's first period. (b) The path of the strip, 0.6\,m from the clamp, through one slalom course with a 5\,g payload. Grey lines are the rods, the shaded region indicates the clamp limits, and collisions are denoted with a (\(\times\)).}
\label{fig:transport}
\end{figure}

Accuracy is tested on two tasks, each planned through a model and executed without feedback (\cref{fig:transport}).
In the first, the arm is tasked to move the strip 0.4\,m from rest to rest, minimizing the swing amplitude of the tip after the move.
Plans through our model leave a third to a half of the swing left by plans through DEFORM.
Both predict almost no swing at the end of the plan, so what remains is a representation of each model's error.
Input shaping (ZV, ZVD)~\citep{singer1990preshaping} needs only the strip's first frequency, but takes about twice as long and results in larger residual swing.

In the second, the arm is tasked with navigating the strip through gaps in obstacles outside of the permitted movement range of the arm, requiring a dynamic model.
Each plan is optimized through a model to ensure a minimum 3\,mm gap to a rod, so that only model error can cause a collision.
On an unmodified strip, our model and DEFORM clear every course.
With a 5\,g payload, the effectiveness of the learned residuals diminishes: DEFORM and the DER with a local residual collide at least as often as the fitted DER alone, clearing fewer than 10 courses, while our model clears 20 of 30 courses.

\begin{table}[t]
\centering
\caption{Mean deviation [mm] and one s.d.\ over five trainings on the ideal setup and on an imperfect one, before and after its imperfections are fitted. \(^\dagger\)1 of 10 rollouts diverged.}
\label{tab:dist}
\setlength{\tabcolsep}{2.4pt}
\small
\begin{tabular}{l cccc}
\toprule
Setup & T, I1, I2 & X1--X3 & L10, L20 & R1, R2 \\
\midrule
Ideal & \sd{0.22}{0.03} & \sd{0.33}{0.07} & \sd{0.37}{0.07} & \sd{0.41}{0.01} \\
Imperfect, unchanged & \sd{1.40}{0.06} & \sd{3.55}{0.26} & \sd{10.6}{0.05} & \sd{1.59}{0.00}\(^\dagger\) \\
Imperfect, fitted & \sd{0.53}{0.08} & \sd{1.00}{0.57} & \sd{0.60}{0.12} & \sd{0.40}{0.02} \\
\bottomrule
\end{tabular}
\end{table}

\subsection{Toward real conditions}\label{sec:realistic}\label{sec:real}
The experiments so far assume a perfectly mounted strip without any observation noise.
Applying the method unchanged to the imperfect setup severely degrades the predictions (\cref{tab:dist}).
However, most such errors can be corrected by direct fitting. 
The roll and pitch of the strip in the clamp and its rest twist are added as unknowns, the model is given the clamp angle as measured by the camera, and this removes more than 74\,\% of the added error.

\begin{table}[t]
\centering
\caption{The deviation from the camera [mm RMS] for the first 3\,s and the whole video, measured as the mean of three videos.}
\label{tab:real}
\setlength{\tabcolsep}{4pt}
\small
\begin{tabular}{l c c}
\toprule
Model & Training (345\,mm) & Transfer (309\,mm) \\
\midrule
DER, fitted & 1.88 / 3.46 & 4.36 / 5.97 \\
\quad + local NN & \second{0.92} / 1.09 & 4.97 / 6.03 \\
DEFORM & \best{0.84} / \best{0.79} & \second{4.01} / \second{4.70} \\
\midrule
\textbf{Ours} & 1.15 / \second{1.03} & \best{3.38} / \best{3.32} \\
\bottomrule
\end{tabular}
\end{table}

\begin{figure}[t]
\centering
\includegraphics[width=\columnwidth]{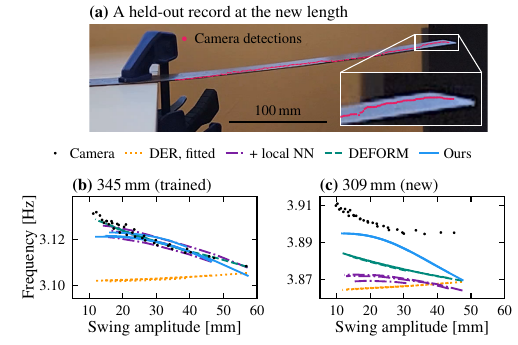}
\caption{Demonstration of a simplified experiment on real footage. (a) A frame of a transfer video (309\,mm free) with the detected profile overlaid. (b, c) Swing frequency at 3/4 span against amplitude at the trained and the new length.}
\label{fig:real}
\end{figure}

To provide evidence that inaccuracies in observations are tractable for this method, we test a simplified experimental setup with real video (\cref{fig:real}): modelling the vertical vibration of a cork-backed ruler plucked by hand.
Considering only the planar part of \cref{eq:lagrangian} and adding a learned law for the internal damping of the cork, we otherwise produce a learned material primitive as before.
Every model is trained once on three videos at a free length of 345\,mm and additionally evaluated on three videos at 309\,mm without retraining.
While the models produce similar frequency response at the trained length, our method is better able to generalize to a new length (\cref{tab:real}).

\section{Discussion and Conclusion}\label{sec:conclusion}

A single 15\,s video was captured in simulation by two cameras, training a model that recovers the torsional stiffening with respect to curvature to within 3\,\%.
This same model was tested in new configurations such as adding a payload or constrained between two rollers, halving the error of existing residual-based approaches.
With a time cost comparable to the baselines, the model can be used in planning tasks such as transport and obstacle avoidance, achieving similar gains in performance.
Together, these three successes provide evidence that a learned Lagrangian model can act as a material primitive, disentangling the physics of the problem from its configuration.

Some limitations and considerations remain.
On problems dominated by the fundamental frequency (I2), our method did not perform better than existing methods, suggesting that its primary value lies in generalization.
Furthermore, much of this analysis is based purely on simulation results, where part of the observed nonlinearity may be discretization artifacts.
Preliminary results of a simplified model tested on a plucked ruler support the generalizability argument, however.

Final validation of our hypothesis rests on the implementation of the described experiments.
The setup described relies purely on camera data and, beyond some additional fitting of imperfection, requires no modifications to operate on real data.
At the strains explored, the chosen steel is, by design, a nearly linearly elastic material.
Geometric behaviors, such as torsional stiffening and cupping of the steel with increasing curvature, are instead the primary source of nonlinearity.
The primary risk in moving to real data is whether these nonlinearities are identifiable against the inherent noise and inaccuracy of the setup.


\rev
\clearpage 
\bibliographystyle{unsrtnat}
\bibliography{references}

\end{document}